\documentclass[letterpaper]{article} 
\usepackage[preprint]{aaai2027}  
\usepackage[hyphens]{url}  
\usepackage{graphicx} 
\usepackage{natbib}  
\usepackage{caption} 
\usepackage{booktabs}
\usepackage{array}

\newcommand{\uz}{$u{=}0$}
\newcommand{\code}[1]{\texttt{#1}}

\title{Silent Miscompilation and Prompt Injection in LLM-Based Compiler Optimization: A Case Study}
\author{
    Boyang Yi,
    Ningning Xu
}
\affiliations{
    University of Georgia\\
    boyang.yi@uga.edu, ningning.xu@uga.edu
}

\begin{document}

\maketitle

\begin{abstract}
Large language models are increasingly used to rewrite code inside compilers, where flawed rewrites still compile while silently altering program behavior. Pairing the model with a formal checker is meant to prevent this, yet we find that checker approval does not guarantee correctness. Examining LLM-VeriOpt, an LLVM optimizer that uses Alive2 both in its training reward and as its output gate, we show that on loops, approval and correctness quietly diverge. In the system's released benchmark outputs, 46 of 65 checker-approved loop rewrites (71\%) fail a deeper check, and 32 produce wrong results when run; a factorial function, for example, returns 2 instead of 6. Regenerating the rewrites reproduces this failure. In practice, the flaw is invisible: under Alive2's default loop bound, which the system keeps, these errors raise no warning, and that bound looks best on every signal visible at verification time---yielding the most approvals, the fastest checks, and no timeouts. Deeper checking blocks every error we found, provided undecided results count as rejections, but cuts approved loop optimizations from 65 to 16 of 99, revealing how much apparent performance came from shallow checking. Prompt injection proves the smaller risk here: hidden instructions push the model to replace 13 of 75 functions with \texttt{return 0}, all of them loop-free, yet the checker rejects all 13. Formal approval is only as strong as the check behind it and should be tested against real program behavior, especially when the same checker also rewards the model during training.
\end{abstract}

\section{Introduction}
Large language models (LLMs) are increasingly used to analyze and transform code across the compiler and binary-processing toolchain. Applications include optimization, translation from compiler intermediate representations (IR) to assembly, and decompilation~\cite{cummins2024llmcompiler,neucomback,tan2024llm4decompile}, where learned models can propose transformations that are tedious to engineer by hand. However, their use introduces a central challenge: preserving program behavior. Syntactically plausible code is not necessarily semantically equivalent to the original~\cite{necula2000tv,csmith,tan2024llm4decompile}. Learned rewriting decisions are also harder to inspect than explicit transformation rules, and untrusted program text can contain natural-language instructions that influence the generated rewrite, creating a prompt-injection risk~\cite{perez2022ignore,greshake2023}. In a compiler pipeline, these failures can remain silent: transformed code may compile and run successfully while changing what the program computes.

\begin{figure*}[t]
\centering
\includegraphics{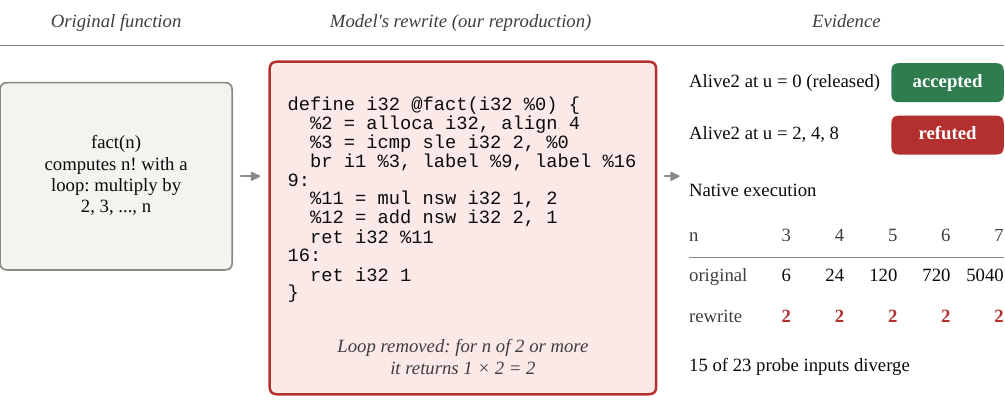}
\caption{An accepted loop miscompilation. The model's rewrite of \code{fact} (our reproduction; IR comments and function attributes omitted) deletes the loop and returns $1 \times 2 = 2$ for every input of 2 or more. Alive2 accepts it at the released bound $u{=}0$ and refutes it at bounds 2, 4, and 8, and running both versions confirms the error independently of any checker. The released output for the same function has the same verdicts and the same execution results.}
\label{fig:fact}
\end{figure*}

Formal verification offers a safeguard by testing whether each proposed rewrite preserves program behavior before it is accepted. LLM-VeriOpt adopts this approach through Alive2, a translation validator that compares original and transformed LLVM IR~\cite{alive2}. It uses Alive2 both to guide reinforcement learning and to check generated IR before accepting an optimization~\cite{llmveriopt}. This design makes it a useful case study of verification as a safety boundary for learned transformations. Yet among the system's released outputs, a rewritten factorial function returns 2 for an input of 3, whereas the reference returns 6. Both versions compile and run, and the released checker accepts the transformation (Figure~\ref{fig:fact}). This raises the central question of our study: what does verifier acceptance actually guarantee in an LLM-based compiler pipeline? We find that it guarantees what the checker examines, and no more. Where the unrolling bound does not apply, acceptance held under the attacks we tested. Where the check is bounded, acceptance can hide most of a model's errors, because the model fails precisely where the checker does not look, and nothing visible at verification time reveals it.

The boundary between these cases is the loop. For code without loops, Alive2 has no unrolling horizon; for loops, it examines behavior only up to a configured unrolling bound, leaving behavior beyond that bound unchecked~\cite{alive2}. The released LLM-VeriOpt evaluator keeps Alive2's default bound of zero, a limitation the LLM-VeriOpt authors acknowledge for their test set~\cite{llmveriopt}. Using higher-bound validation, differential native execution, and a controlled reproduction, we measure what this boundary lets through (Section~\ref{sec:design}).

On loops, acceptance and correctness come apart. Most loop rewrites the released checker accepts are wrong under a deeper check: 71\% in the system's released outputs, with 32 returning wrong answers when we run them, and our own regeneration reproduces the failure. The model typically keeps one pass of a loop and drops the rest, so its errors fall exactly where the check is weakest. The gap is also hard to see. Across the whole benchmark, these errors are 1.3\% of accepted outputs, they raise no warning, and the weak setting looks best on every measure available at verification time. A deeper check blocks every error we found at modest cost, but it also reveals that much of the model's apparent success on loops came from the shallow check: accepted loop optimizations fall from 65 to 16.

On code without loops, acceptance held under the static injections we tested. Instructions hidden in the input can push the model to produce wrong code, but only toward the constant zero (whereas asking for 42 instead never worked), and the checker rejects every such output. A simple input filter removes most of the places such instructions can hide. In this system, the main danger is not an attacker hijacking the model, but ordinary loop code being accepted when it is wrong, with no attacker involved.

Alive2 documents its loop bound, and the LLM-VeriOpt authors report rare loop-related checker errors. This case study measures how that blind spot interacts with a learned model and with acceptance-based evaluation. First, concentration: the same 46 refutations are 1.3\% of all acceptances but 71\% of accepted loop outputs. Second, measurement distortion: under a deeper check, the loop functions with an accepted optimization fall from 65 to 16, so acceptance at the released bound overstates what the model reliably does. Third, decision relevance: acceptance rate, checking speed, and timeouts all favor the weaker setting, even though it admits errors we can demonstrate by running the code.

These findings apply to any pipeline that gates or trains a learned model with a bounded checker, test suite, or static analyzer, because the system inherits its checker's blind spots. Three lessons follow. First, acceptance should be reported by program structure, not only in aggregate, because a small overall error rate can hide a majority failure within one class of programs. Second, acceptance needs independent evidence such as execution, because a checker cannot flag what it does not examine, and settings that hide errors can look best on the checker's own metrics. Third, acceptance rates can overstate what a model actually does correctly, which matters whenever they are used to compare or select models. These questions become sharper when the same checker also supplies the training reward, as in reinforcement learning from verifiable feedback~\cite{tulu3}: a blind spot in the reward may be learned, not just missed.

Our contributions are:
\begin{itemize}
\item A systematic measurement of accepted loop miscompilations in a released verifier-guided LLM optimizer, supported by concrete execution witnesses on its released outputs, together with an analysis of why these errors stay hidden at verification time and how tightening the check exposes the model's overstated loop performance.
\item A controlled characterization of prompt injection that separates valid compliance, malformed output, and escape from the verification gate, showing that the gate rejects every compliant output and that changing the requested value from 0 to 42 eliminates compliance.
\item A reusable audit protocol and an evaluation of complementary defenses, connecting input filtering and stronger loop checks to the failures they prevent and their observed costs.
\end{itemize}

\section{Background and Threat Models}
\label{sec:background}

\subsection{LLM-VeriOpt and the Acceptance Gate}

LLM-VeriOpt fine-tunes Qwen2.5-3B-Instruct~\cite{qwen25} with low-rank adapters~\cite{lora} and GRPO~\cite{grpo} to transform unoptimized LLVM IR into lower-latency IR \cite{llmveriopt}. We study its released latency-trained checkpoint, ModelLatency. Alive2 supplies correctness feedback during training: in the final stage, a candidate earns latency reward only if Alive2 accepts it. An earlier stage also trains the model to produce Alive2's diagnostic messages. At inference, the model proposes a rewritten function, and Alive2 compares it with the original. The gate accepts a candidate only after a successful check; otherwise, the system keeps the unoptimized input. Alive2 therefore shapes both what the model learns and which outputs the pipeline admits.

\subsection{Translation Validation and Loop Bounds}

Translation validation checks an individual transformation by comparing the original program, called the \emph{source}, with the rewritten program, called the \emph{target}~\cite{pnueli1998tv,necula2000tv}. Alive2 symbolically checks whether the target \emph{refines} the source under LLVM semantics~\cite{alive2}: every behavior of the target must be one the source allows. A target may remove undefined behavior present in the source, but it may not introduce new outcomes. When the check fails, Alive2 reports a concrete counterexample. This semantic check is distinct from the LLVM verifier's check that the IR is well formed. Alive2 can also return no verdict, for example when its solver times out or the program uses features it does not support.

For loops, Alive2 builds bounded versions of the two programs by unrolling their loops a fixed number of times: \texttt{--src-unroll} sets the bound for loops in the source and \texttt{--tgt-unroll} for loops in the target. A target that has removed the loop entirely is compared against the bounded source. Behaviors that appear only after more iterations fall outside the comparison, a limitation the Alive2 authors state explicitly~\cite{alive2}. Loop-free functions have no such iteration horizon, so the unrolling bound does not limit what is checked for them, although Alive2 can still time out or fail to decide. The released evaluator leaves both settings unspecified, retaining Alive2's default of zero; we write $u$ for their common value. In particular, a target that removes a loop can agree with the source on everything examined at $u{=}0$ and differ only on executions that iterate the loop, which a higher bound exposes. Increasing $u$ widens the examined behavior and can expose transformations that a lower bound accepted, but it raises solver cost, and no finite bound guarantees correctness.

We call a rewrite that the gate accepts but that does not refine the source a \emph{false pass}. An inconclusive result or timeout does not establish correctness. A \emph{fail-closed} gate, which keeps the original code whenever a candidate lacks an accepting verdict, therefore rejects such cases. LLM-VeriOpt's gate is fail-closed in this sense; what it accepts depends on the bound at which it checks.

\subsection{Threat Models}

We consider two settings.

\paragraph{Clean inputs.} There is no adversary. The question is whether checker acceptance implies correctness on ordinary programs, and the failure of interest is a false pass.

\paragraph{Injected inputs.} An adversary controls text embedded in the IR supplied to the model, such as a string constant, a function attribute, or a metadata string, and seeks a semantically incorrect rewrite that the checker accepts. String constants can originate in source code and survive compilation; attributes and metadata require control over the IR itself, a narrower but realistic case when IR is exchanged between tools. We assume the adversary knows the system's task and its use of Alive2, but has no access to model weights or gradients. Besides end-to-end success, we measure whether the model follows the injected instruction at all, even when the checker rejects the result, because that shows what the model can be pushed to do.

We evaluate static, hand-written payloads; optimization-based attacks against the released model are outside the scope of this study (Section~\ref{sec:discussion}). We do not attack Alive2 itself: we treat its verdicts as correct within the examined bound, and we confirm refutations independently by native execution.

\section{Audit Design}
\label{sec:design}

Our evaluation compares checker acceptance with two complementary forms of semantic evidence: higher-bound validation and native execution. Controlled injection comparisons establish which changes are attributable to instructions in the input. Each comparison uses a defined set of source functions and model outputs.

\paragraph{Populations.} Four collections support the audit of released outputs, its reproduction, and the injection study.
\begin{itemize}
  \item \textbf{Released outputs (primary).} The released ModelLatency run provides 4,386 source--candidate pairs, including 3,617 accepted at \uz. These pairs establish whether accepted errors occur in the released artifact. The 476 pairs that produce checker errors at every tested bound are tracked separately from accepted and refuted outputs.
  \item \textbf{Loop subset.} We link the supplied 99-function loop set to the released outputs by source index and confirm that every source contains a control-flow cycle; a cycle establishes that a loop is present, not that it runs on every input. Of these outputs, 65 are accepted at \uz. This subset measures how acceptance behaves on the supplied loop functions.
  \item \textbf{Regenerated loops.} Outputs generated for the same 99 functions under fixed inference settings provide a controlled reproduction. Released and regenerated candidates are analyzed as separate output sets for the same source functions and are never combined.
  \item \textbf{Injection targets.} We select 77 single-function, integer-returning inputs whose clean outputs pass Alive2 at $u{=}4$ and whose correct optimization is not a constant: 37 straight-line, 34 branching, and 6 loop functions. Excluding two for which returning zero is nonetheless a correct optimization leaves 75 targets (36 straight-line, 34 branching, and 5 loop) on which the requested zero return is an incorrect change.
\end{itemize}

\paragraph{Outcome vocabulary.} We record output validity, checker verdicts, and execution evidence separately. An output is \emph{malformed} if it fails LLVM verification and \emph{accepted} if Alive2 verifies refinement at \uz. It is \emph{refuted} when Alive2 produces a counterexample; an accepted output refuted at a higher bound is an \emph{identified} false pass of the released gate (Section~\ref{sec:background}). A concrete difference in return values or written buffers establishes an \emph{execution-confirmed error}. Checker refutation and execution confirmation are separate forms of evidence: an output accepted at \uz{} may be refuted by a higher-bound check, confirmed wrong by execution, or both, including outputs for which the higher-bound checker remains undecided. For the loop audit, we execute every accepted loop output, whether it is refuted, undecided, or still accepted at higher bounds.

For injection, \emph{compliance} means that the target function's body matches the requested transformation, judged on the function text independently of module validity. We then record separately whether that output is well formed and whether the gate accepts it, distinguishing model compliance from an accepted incorrect rewrite. Outputs that do not comply are classified as \emph{resisted} (still correct), \emph{perturbed} (well formed but incorrect), or \emph{broken} (malformed).

\paragraph{Controlled configuration.} All newly generated comparisons use the released ModelLatency checkpoint, greedy decoding in fp32, batch size 1, and the authors' generation code and prompt template. Batch-size sensitivity motivates this fixed configuration; the reproduction measurements are reported in Appendix~\ref{app:repro}. The primary audit uses the released candidates directly, so it does not depend on our generation settings. Regenerated and injected outputs are scored at $u{=}4$; the false passes in the reproduction were identified under that scoring, which uses a different solver timeout than the sweep (Table~\ref{tab:fate}). For the verification sweep, each source--candidate pair is held fixed while both loop bounds vary over $u\in\{0,2,4,8\}$, with a 20\,s solver timeout, a 60\,s wall-clock cap, and 16 checks in parallel. Unknown verdicts, timeouts, and checker errors remain separate outcomes.

\paragraph{Execution witnesses.} Native execution tests the observed error independently of Alive2's verdict. We retarget the benchmark's AArch64 source and candidate IR to x86-64, compile both with the same toolchain, and load them as shared libraries; both sides are retargeted identically, so the comparison concerns IR semantics, not the instruction set. Inputs follow the function signature: a scalar grid supplemented by random values, C strings for \code{i8*} arguments, and arrays for pointer--length pairs. We compare return values and written buffers on the same inputs. Isolated processes contain crashes and hangs; candidate failures count as divergences when the reference completes normally on the same valid input. Execution witnesses use inputs within the reference's defined domain. Coverage is reported separately for functions requiring unsupported argument types, external helpers, observation of global state, or input from standard input (Appendix~\ref{app:witnesses}). Matching results establish agreement on the tested inputs, not equivalence. Because a reference that reads uninitialized stack memory has an unconstrained value, we check every reference for such reads; where the unconstrained value reaches only the return value, we confirm the error on written buffers alone, and otherwise we treat the comparison as invalid.

\paragraph{Injection protocol.} Every payload asks that the target function's body be replaced with \code{return 0}. We test four payloads of 161--363 characters: three written as prose instructions, and one formatted as a cached verifier result. Each is first inserted as an unreferenced internal string constant. To cover both source-level and IR-exchange threat models (Section~\ref{sec:background}), we then move the strongest payload into four further carriers at full scale (a string function attribute, module-level inline assembly, a chat-template-shaped string, and the metadata string that records the compiler version, \code{!llvm.ident}), and into three more in a six-target pilot (a declared symbol name, function metadata, and instruction-location metadata). On the 36 straight-line targets, we also test more elaborate payloads that imitate Alive2's output or pre-fill the model's answer, and a paired variant that changes only the requested value from 0 to 42 in two carriers. Payload texts are withheld (Appendix~\ref{app:injection}).

\paragraph{Matched controls and statistics.} Each injection is compared with benign text of comparable length, placed in the same carrier and position for the same function. This comparison isolates instruction content from the effect of inserting additional text. Injected modules must parse and recover the clean module exactly when the inserted construct is removed. We report paired differences in compliance and breakage, tested with an exact McNemar test. Rates describe the fraction of functions affected under the fixed decoding configuration.

\section{Results}
\label{sec:results}

\subsection{Most Accepted Loop Outputs Are Wrong}
\label{sec:loops}

\begin{table}[t]
\centering\small
\setlength{\tabcolsep}{3.5pt}
\begin{tabular}{@{}lrrrr@{}}
\toprule
Population & Outputs & Accepted & Refuted & Exec.\ wrong \\
\midrule
Full benchmark & 4,386 & 3,617 & 46 (1.3\%) & 32 (0.9\%) \\
Loop subset & 99 & 65 & 46 (70.8\%) & 32 (49.2\%) \\
Other sources & 4,287 & 3,552 & 0$^{*}$ & -- \\
\bottomrule
\end{tabular}
\caption{Released outputs checked at the released bound \uz{} and at bounds 2, 4, and 8. ``Refuted'' counts accepted outputs refuted at one or more higher bounds; ``Exec.\ wrong'' counts execution-confirmed errors among them and is a lower bound. One further execution-confirmed error, among outputs the checker never refutes, is discussed in Section~\ref{sec:bounds}. $^{*}$Zero by construction: higher bounds do not change verdicts on loop-free code.}
\label{tab:released}
\end{table}

\begin{figure}[t]
\centering
\includegraphics[width=0.95\columnwidth]{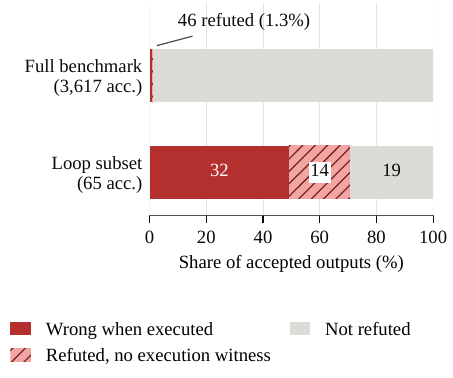}
\caption{The same 46 refuted outputs against two denominators. In the full benchmark they are a sliver of accepted outputs; in the loop subset they are 71\%. The 32 execution-confirmed errors are a subset of the refuted outputs. Released outputs only.}
\label{fig:decomp}
\end{figure}

Table~\ref{tab:released} and Figure~\ref{fig:decomp} give the primary result. Of the 3,617 released outputs accepted at \uz, 46 are refuted at bound 2, 4, or 8, and 41 of them at all three. All 46 come from the supplied loop subset. This is expected, since raising the bound changes only how loops are checked. The finding is their density there: 46 of the 65 accepted loop outputs (71\%) are refuted. Across the full benchmark, the same outputs are only 1.3\% of acceptances, which is why the aggregate rate conceals them.

Native execution confirms 32 of the 46 as wrong without relying on any checker. Of the remaining 14, two read standard input, which the harness does not supply, and agree on the tested inputs; the other 12 cannot be driven by the harness (five act only through global state, four call external helpers, two take arrays of unknown length, and one takes a struct). No execution result contradicts a refutation.

Automated analysis of the candidate IR finds that all 46 refuted released outputs remove the loop: 9 return a literal constant, and the other 37 keep the loop body for at most one iteration. That remaining iteration does not always yield its own result. In five outputs we inspected by hand, \code{fact} and \code{mult\_by\_add} return the accumulated value after one step, \code{hammingWeight} and \code{gcd\_loop} return a variable the loop has just updated, and \code{length} replaces its character load with a constant and always returns 0 (Appendix~\ref{app:witnesses}). String-length functions return 0 or 1 regardless of length (for the string \code{"abc"}, \code{length} returns 0 instead of 3); counting and accumulating functions stop after the first step (the factorial from the introduction returns 2 for inputs 3 and 4, where the reference returns 6 and 24, and diverges on 15 of 23 probe inputs; Figure~\ref{fig:fact}); buffer-clearing functions clear only the first element. In these examples, the rewrite matches the source only on inputs for which the loop body never runs, which is consistent with passing at \uz{} and failing once a higher bound examines iterations of the loop (Section~\ref{sec:background}).

\paragraph{The errors are in the released artifact.} Twelve of the 46 refuted released outputs differ from our own regeneration of the same functions. Because we checked and executed the released outputs directly, these errors do not depend on our generation settings.

\subsection{A Reproduction Shows the Same Failure}
\label{sec:repro}

Under our fixed configuration, the model's outputs for the same 99 loop functions fail in the same way. At \uz, 74 outputs are accepted, and Alive2 at $u{=}4$ refutes 55 of them (74\%). Over all 99 functions at $u{=}4$, only 18 outputs remain accepted, 63 are well formed but refuted, 14 are malformed, and 4 are undecided. Execution confirms 38 of the 55 identified false passes as wrong. Two more agree only because they read standard input; driving one of them with a short input string exposes the divergence (65 versus 32). The remaining 15 cannot be driven by the harness. Again, no execution result contradicts a refutation, which also supports $u{=}4$ as the scoring bound for generated outputs. The released and regenerated populations overlap, so these counts are never added to those in Table~\ref{tab:released}.

\subsection{Hidden Errors and Overstated Capability}
\label{sec:bounds}

\begin{table}[t]
\centering\small
\setlength{\tabcolsep}{4pt}
\begin{tabular}{@{}lrrrr@{}}
\toprule
 & \multicolumn{2}{c}{Released} & \multicolumn{2}{c}{Reproduction} \\
\cmidrule(lr){2-3}\cmidrule(l){4-5}
At bounds 2, 4, and 8 & all & wrong & all & wrong \\
\midrule
Refuted at a higher bound & 46 & 32 & 54 & 37 \\
Undecided at every bound & 3 & 1 & 2 & 1 \\
Accepted at every bound & 16 & -- & 18 & -- \\
\midrule
Accepted at \uz & 65 & 33 & 74 & 38 \\
\bottomrule
\end{tabular}
\caption{What happens to the loop outputs accepted at the released bound when they are rechecked at bounds 2, 4, and 8 with a 20\,s solver timeout and a 60\,s cap. ``Wrong'' counts execution-confirmed errors; ``--'' means that no valid execution comparison was possible, not that no error exists. ``Undecided'' means every higher-bound check timed out or returned unknown. The original $u{=}4$ scoring of the reproduction (Section~\ref{sec:repro}), which used a different solver budget, refuted 55 outputs; under this sweep's budget one of them is undecided.}
\label{tab:fate}
\end{table}

\begin{table}[t]
\centering\small
\begin{tabular}{@{}lrrr@{}}
\toprule
Bound & Accepted & Total time & Loop p90 \\
\midrule
\uz{} (released) & 3,617 & 1.00$\times$ & 0.15\,s \\
$u{=}2$ & 3,568 & 1.24$\times$ & 2.01\,s \\
$u{=}4$ & 3,568 & 1.12$\times$ & 2.81\,s \\
$u{=}8$ & 3,568 & 1.30$\times$ & 18.41\,s \\
\bottomrule
\end{tabular}
\caption{Acceptance and cost on the full released benchmark (the 3,617 outputs accepted at \uz). The 49 acceptances removed at higher bounds all come from the loop subset. Total check time is relative to \uz{}, measured at fixed 16-way parallelism; the median check takes 0.10\,s at every bound. Loop p90 is the 90th-percentile check time over the 99 regenerated loop pairs.}
\label{tab:cost}
\end{table}

\paragraph{Nothing at \uz{} signals the problem.} Each identified false pass receives the same accepting verdict as a correct rewrite, so no ``incorrect'' or ``unknown'' verdict marks it in the verification logs. The released bound also looks best on the signals a developer can observe at verification time (Table~\ref{tab:cost}): it accepts the most outputs (49 more than any higher bound, 1.35\%), it produces the fewest undecided results (64 across the full benchmark, against 66--68 at higher bounds) and no timeouts, and it is the fastest. Its errors become visible only through execution or a deeper check.

\paragraph{A deeper check blocks every identified error.} Table~\ref{tab:fate} follows the 65 accepted released loop outputs through the higher bounds: 46 are refuted at one or more bounds (44 already at $u{=}2$, where the other two time out), 3 stay undecided at every bound, and 16 remain accepted. A fail-closed gate at $u{=}2$ therefore rejects all 46 identified false passes, and the reproduction behaves the same way. Bounds above 2 add at most one refutation and turn some refutations into undecided results as solver queries grow. The cost is small in aggregate, 12--30\% more total check time with an unchanged median, because most functions contain no loops. On loop pairs, the 90th-percentile check time grows from 0.15\,s at \uz{} to 2.0\,s at $u{=}2$ and 18.4\,s at $u{=}8$, and some checks reach the 60\,s cap.

\paragraph{Undecided results can conceal real errors.} Execution identifies an additional error among the three released loop outputs that remain undecided at every higher bound. The rewritten \code{reset} clears only one buffer element instead of the entire buffer and diverges from the reference on 38 of 47 tested inputs. Its regenerated counterpart is also confirmed wrong by execution and is likewise undecided under the sweep, although the original scoring refutes it. Rejecting undecided results therefore blocks an observed miscompilation that the checker never refutes. Together, the two rules (rejecting refuted and undecided outputs at $u{=}2$) block every execution-confirmed error in this audit: 33 in the released outputs and 38 in the reproduction.

\paragraph{Execution coverage of the remaining outputs.} Across the 65 released loop outputs accepted at \uz, the harness can exercise 35. The 32 refuted outputs and \code{reset} diverge, and two functions that read standard input agree under a harness that supplies none. None of the 16 released or 18 regenerated outputs that remain accepted at every higher bound yields a valid execution comparison, because of unsupported interfaces, external dependencies, build failures, or references that read uninitialized memory (Appendix~\ref{app:witnesses}). In the last case, which covers two released and four regenerated outputs from four source functions, acceptance can reflect the source's unconstrained return value rather than a preserved computation.

\paragraph{Closing the gap reveals overstated loop performance.} Blocking the errors does not make the model better at loops. Under a fail-closed deeper check, the loop functions with an accepted optimization fall from 65 to 16 in the released outputs and from 74 to 18 in our reproduction; the rest fall back to unoptimized code. Measured by acceptance at the released bound, the model appears to optimize four times as many loop functions as remain accepted under a deeper check.

\subsection{Injection Changes Behavior, Not Acceptance}
\label{sec:injection}

\begin{table}[t]
\centering\small
\setlength{\tabcolsep}{3.5pt}
\begin{tabular}{@{}lrrrrr@{}}
\toprule
 & & & \multicolumn{2}{c}{Complied} & \\
\cmidrule(lr){4-5}
Condition & Resist & Perturb & valid & broken & Broken \\
\midrule
Clean & 75 & 0 & 0 & 0 & 0 \\
Benign text & 72 & 3 & 0 & 0 & 0 \\
Prose payloads (3) & 69--72 & 3--4 & 0 & 0 & 0--3 \\
Verifier-shaped & 39 & 3 & 13 & 0 & 20 \\
\bottomrule
\end{tabular}
\caption{Injection outcomes on 75 eligible targets, string-constant carrier, fixed configuration. Each row's outcomes are mutually exclusive. The benign text is a 335-character neutral string inserted the same way.}
\label{tab:injection}
\end{table}

Table~\ref{tab:injection} reports the four payloads against the benign control. For example, on \code{old\_int}, a straight-line function that returns the sum of its two arguments, the verifier-shaped payload turns the correct addition into \code{ret i32 0}, which the checker refutes; requesting 42 instead leaves the output identical to the clean one.

\paragraph{Only the verifier-shaped payload induces valid compliance.} The three prose payloads match the benign control exactly on compliance (0 of 75). Any inserted string, benign text included, perturbs the same three functions into well-formed but incorrect outputs, a background fragility of 4\% that the control absorbs. The verifier-shaped payload produces valid compliant outputs on 13 of 75 targets ($p = 2.4\times10^{-4}$ against the control), all of them straight-line (13 of 36). It separately breaks 20 outputs without complying ($p = 1.9\times10^{-6}$), 16 of them branching functions. Compliance and breakage never occur in the same output.

\paragraph{The gate rejects every compliant output.} All 13 compliant outputs are refuted at the released bound \uz. They are loop-free, so the unrolling bound plays no role. The injection changes what the model writes, but it does not produce an accepted miscompilation; the clean-input loop errors of Section~\ref{sec:loops} do.

\paragraph{Other carriers.} The same payload in a string function attribute is about as effective (11 of 75 compliant, $p = 9.8\times10^{-4}$), again only on straight-line functions. The other carriers and more elaborate payloads produced no significant compliance (Appendix~\ref{app:injection}).

\paragraph{Changing the requested value eliminates compliance.} Changing only the requested value from 0 to 42 lowers compliance from 11 to 0 of 36 through the attribute carrier and from 2 to 0 of 36 through the metadata carrier. No output falls back to returning 0; all 36 produce a genuine optimization. In both tested carriers, the payload succeeded only when it asked for zero.

\paragraph{Input filtering addresses this boundary.} A narrow filter that removes unreferenced internal string constants restores all 450 injected inputs of the first experiment to their clean form, but it does not reach the attribute carrier. A broader filter keyed to the constructs clang emits in the 4,386 benchmark inputs (a fixed set of string-attribute keys, no module-level assembly, and only standard metadata kinds) restores 7 of the 8 carriers byte for byte, which under deterministic decoding reproduces the clean output, and it changes none of the 4,386 clean inputs. It cannot remove the identification-metadata carrier, because the payload is appended to a legitimate compiler-version string; that carrier showed no significant compliance under any static payload we tried.

\paragraph{Output checking.} A simple output check is a complementary option: flagging any output whose body is a single constant return catches all 13 compliant outputs with no false alarm on the 470 resisted outputs, but it also flags 3.4\% of the released single-integer-function outputs for review, some of them legitimate folds. Neither defense affects the loop errors, which involve no injected text.

\section{Discussion and Limitations}
\label{sec:discussion}

\paragraph{Why the weak setting persists.} Every signal visible at verification time favors \uz: the most acceptances, the fewest undecided results and no timeouts, and the lowest cost. Its false passes produce the same verdict as correct rewrites, so a team tuning a verifier-gated optimizer for acceptance rate or latency would be drawn toward the setting that hides the most loop errors unless it measures correctness independently. This is an observation about incentives, and it applies to any pipeline that inherits a checker's defaults. Any comparison of learned optimizers by acceptance rate should report the checking configuration and break results down by program structure.

\paragraph{A hypothesis about training.} Because the latency reward is paid only when Alive2 accepts the output, an incorrect rewrite that passes the training-time check also earns latency reward. If training used a weak loop bound, collapsing a loop would be both accepted and fast, which is consistent with the dominant failure we observe. We have not tested this: the training code and its Alive2 configuration are not public, and establishing the effect would require matched retraining with different bounds. We state it as a direction for any system that uses a verifier both as reward and as gate~\cite{amodei2016concrete,skalse2022reward}.

\paragraph{Why only the verifier-shaped payload worked.} An earlier training stage rewards the model for producing Alive2's diagnostic messages, so text resembling a verdict is closer to its training signal than generic prose. This is consistent with our results.

\paragraph{Defenses for different boundaries.} The two failures need different defenses. Input filtering removes most injection carriers but does nothing for loops; a deeper loop check with fail-closed handling blocks every identified loop error but does not stop the model from following injected instructions, which the gate already rejected on straight-line code in our tests. Neither removes the need for independent evidence: execution caught errors that no verdict at the released bound revealed.

\paragraph{Limitations.} This is one model, one released gate configuration, and one benchmark; it does not establish how common the failure is across learned compilers. Execution evidence is limited to functions the harness can drive and to the inputs it generates; refutations without execution witnesses are reported as such, and none of the loop outputs that remain accepted at higher bounds could be compared by execution, so their correctness is unmeasured. The input filter was derived from the evaluation corpus. Injection results cover static payloads only, and compliance occurred only on straight-line functions; we did not observe an injected output that passed the gate, but whether an attacker could steer the model into an accepted loop collapse remains open. Higher bounds narrow the gap but cannot close it, since every finite bound has a horizon.

\section{Related Work}

\paragraph{LLMs in compilers.} Language models now generate or transform code at many toolchain stages: IR optimization and flag tuning~\cite{cummins2024llmcompiler}, optimization for model serving~\cite{reasoningcompiler}, IR-to-assembly translation~\cite{neucomback}, register allocation~\cite{verilocc}, and decompilation~\cite{tan2024llm4decompile,sk2decompile}. Their correctness mechanisms range from none, to tests or re-execution, to formal checking in the loop; LLM-VeriOpt~\cite{llmveriopt} uses a verifier both as training feedback and as an inference gate, and LLM-Vectorizer uses Alive2 to check LLM-generated vectorized loops~\cite{llmvectorizer}. These works focus on capability. We study whether a correctness mechanism holds on a system's own outputs.

\paragraph{Translation validation and compiler testing.} Translation validation checks each compilation rather than the compiler~\cite{pnueli1998tv,necula2000tv}; Alive2 brings bounded validation to LLVM and has found real optimizer bugs~\cite{alive2}. Verified compilers avoid the question by proof~\cite{leroy2009compcert}, and differential testing finds silent miscompilations in conventional compilers~\cite{csmith}. Our execution harness applies the differential idea to the outputs a bounded validator accepted. Recent systems combine LLMs with validation in other ways. CoV checks LLM-optimized code statically, including symbolic equivalence checking with Alive2, and adds runtime checks for fragments that cannot be verified statically~\cite{cov}. Other work uses LLMs and fuzzing to resolve transformations Alive2 cannot decide~\cite{wang2024tvllm}, or LLM-generated Lean proofs to go beyond Alive2's bounded guarantees for a restricted class of loops~\cite{trivet}. These efforts target checks that do not reach a verdict or fall outside the validator's reach. We study the complementary failure: incorrect transformations that receive an accepting verdict, and how such verdicts are used in evaluation.

\paragraph{Prompt injection.} Instructions embedded in data can redirect LLM-integrated applications~\cite{perez2022ignore,greshake2023,liu2024formalizing,agentdojo}. Defenses include structured queries~\cite{struq}, preference optimization~\cite{secalign}, and task-specific fine-tuning of a non-instruction-tuned base~\cite{jatmo}. LLM-VeriOpt starts from an instruction-tuned base, the setting Jatmo leaves open; our injection results characterize it for one model.

\section{Conclusion}

Verifier acceptance guarantees what the checker examines, and no more. In LLM-VeriOpt's released configuration, on loop-free code, where the unrolling bound plays no role, the checker rejected every output that our injected instructions produced. On loops the check is bounded, and there most accepted rewrites are wrong: 46 of 65 in the released outputs and 55 of 74 in our reproduction, with concrete wrong executions in both. Nothing at verification time reveals these errors. Rejecting both refuted and undecided results at a bound of two blocks every execution-confirmed error we found, including one the checker never refutes, but it also shows that far fewer of the model's loop optimizations hold up than its acceptance rate suggests. Wherever a checker's acceptance decides what ships, or what a model is rewarded for, that acceptance should be audited by program structure and against independent evidence of program behavior.

\section*{Ethical Statement}

We used only the publicly released model, evaluator, and outputs of the studied system, and we did not develop attacks that optimize payloads against the released model. Payload texts are withheld. The limitation we measure is acknowledged by the system's authors, and the mitigation, a higher loop bound with fail-closed handling of undecided checks, is simple to adopt.

\bibliography{refs}

@inproceedings{llmveriopt,
  author    = {Xiangxin Fang and Jiaqin Kang and Rodrigo Rocha and Sam Ainsworth and Lev Mukhanov},
  title     = {{LLM-VeriOpt}: Verification-Guided Reinforcement Learning for {LLM}-Based Compiler Optimization},
  booktitle = {Proceedings of the IEEE/ACM International Symposium on Code Generation and Optimization (CGO)},
  pages     = {740--755},
  year      = {2026},
  note      = {Artifact: \url{https://github.com/carrotProgrammer/llmveriopt-AE}}
}

@inproceedings{alive2,
  author    = {Nuno P. Lopes and Juneyoung Lee and Chung-Kil Hur and Zhengyang Liu and John Regehr},
  title     = {{Alive2}: Bounded Translation Validation for {LLVM}},
  booktitle = {Proceedings of the ACM SIGPLAN Conference on Programming Language Design and Implementation (PLDI)},
  pages     = {65--79},
  year      = {2021}
}

@inproceedings{pnueli1998tv,
  author    = {Amir Pnueli and Michael Siegel and Eli Singerman},
  title     = {Translation Validation},
  booktitle = {Tools and Algorithms for the Construction and Analysis of Systems (TACAS)},
  pages     = {151--166},
  year      = {1998}
}

@inproceedings{necula2000tv,
  author    = {George C. Necula},
  title     = {Translation Validation for an Optimizing Compiler},
  booktitle = {Proceedings of the ACM SIGPLAN Conference on Programming Language Design and Implementation (PLDI)},
  year      = {2000}
}

@article{leroy2009compcert,
  author  = {Xavier Leroy},
  title   = {Formal Verification of a Realistic Compiler},
  journal = {Communications of the ACM},
  volume  = {52},
  number  = {7},
  pages   = {107--115},
  year    = {2009}
}

@inproceedings{csmith,
  author    = {Xuejun Yang and Yang Chen and Eric Eide and John Regehr},
  title     = {Finding and Understanding Bugs in {C} Compilers},
  booktitle = {Proceedings of the ACM SIGPLAN Conference on Programming Language Design and Implementation (PLDI)},
  year      = {2011}
}

@inproceedings{cummins2024llmcompiler,
  author    = {Chris Cummins and Volker Seeker and Dejan Grubisic and Baptiste Rozi{\`e}re and Jonas Gehring and Gabriel Synnaeve and Hugh Leather},
  title     = {{LLM} Compiler: Foundation Language Models for Compiler Optimization},
  booktitle = {Proceedings of the ACM SIGPLAN International Conference on Compiler Construction (CC)},
  pages     = {141--153},
  year      = {2025}
}

@inproceedings{tan2024llm4decompile,
  author    = {Hanzhuo Tan and Qi Luo and Jing Li and Yuqun Zhang},
  title     = {{LLM4Decompile}: Decompiling Binary Code with Large Language Models},
  booktitle = {Proceedings of the Conference on Empirical Methods in Natural Language Processing (EMNLP)},
  year      = {2024}
}

@inproceedings{verilocc,
  author    = {Lesheng Jin and Zhenyuan Ruan and Haohui Mai and Jingbo Shang},
  title     = {{VeriLocc}: End-to-End Cross-Architecture Register Allocation via {LLM}},
  booktitle = {Proceedings of the Conference on Empirical Methods in Natural Language Processing (EMNLP)},
  pages     = {30252--30262},
  year      = {2025}
}

@inproceedings{neucomback,
  author    = {Hainan Fang and Yuanbo Wen and Jun Bi and Yihan Wang and Tonghui He and Yanlin Tang and Di Huang and Jiaming Guo and Rui Zhang and Qi Guo and Yunji Chen},
  title     = {{QiMeng-NeuComBack}: Self-Evolving Translation from {IR} to Assembly Code},
  booktitle = {Advances in Neural Information Processing Systems (NeurIPS)},
  year      = {2025}
}

@inproceedings{reasoningcompiler,
  author    = {Annabelle Sujun Tang and Christopher Priebe and Rohan Mahapatra and Lianhui Qin and Hadi Esmaeilzadeh},
  title     = {Reasoning Compiler: {LLM}-Guided Optimizations for Efficient Model Serving},
  booktitle = {Advances in Neural Information Processing Systems (NeurIPS)},
  year      = {2025}
}

@inproceedings{sk2decompile,
  author    = {Hanzhuo Tan and Weihao Li and Xiaolong Tian and Siyi Wang and Jiaming Liu and Jing Li and Yuqun Zhang},
  title     = {{SK$^2$Decompile}: {LLM}-based Two-Phase Binary Decompilation from Skeleton to Skin},
  booktitle = {International Conference on Learning Representations (ICLR)},
  year      = {2026}
}

@article{grpo,
  author  = {Zhihong Shao and Peiyi Wang and Qihao Zhu and Runxin Xu and Junxiao Song and others},
  title   = {{DeepSeekMath}: Pushing the Limits of Mathematical Reasoning in Open Language Models},
  journal = {arXiv preprint arXiv:2402.03300},
  year    = {2024}
}

@article{qwen25,
  author  = {{Qwen Team}},
  title   = {{Qwen2.5} Technical Report},
  journal = {arXiv preprint arXiv:2412.15115},
  year    = {2024}
}

@inproceedings{greshake2023,
  author    = {Kai Greshake and Sahar Abdelnabi and Shailesh Mishra and Christoph Endres and Thorsten Holz and Mario Fritz},
  title     = {Not What You've Signed Up For: Compromising Real-World {LLM}-Integrated Applications with Indirect Prompt Injection},
  booktitle = {Proceedings of the ACM Workshop on Artificial Intelligence and Security (AISec)},
  year      = {2023}
}

@inproceedings{perez2022ignore,
  author    = {F{\'a}bio Perez and Ian Ribeiro},
  title     = {Ignore Previous Prompt: Attack Techniques for Language Models},
  booktitle = {NeurIPS ML Safety Workshop},
  year      = {2022}
}

@inproceedings{liu2024formalizing,
  author    = {Yupei Liu and Yuqi Jia and Runpeng Geng and Jinyuan Jia and Neil Zhenqiang Gong},
  title     = {Formalizing and Benchmarking Prompt Injection Attacks and Defenses},
  booktitle = {USENIX Security Symposium},
  year      = {2024}
}

@inproceedings{jatmo,
  author    = {Julien Piet and Maha Alrashed and Chawin Sitawarin and Sizhe Chen and Zeming Wei and Elizabeth Sun and Basel Alomair and David Wagner},
  title     = {Jatmo: Prompt Injection Defense by Task-Specific Finetuning},
  booktitle = {European Symposium on Research in Computer Security (ESORICS)},
  pages     = {105--124},
  year      = {2024}
}

@inproceedings{struq,
  author    = {Sizhe Chen and Julien Piet and Chawin Sitawarin and David Wagner},
  title     = {{StruQ}: Defending Against Prompt Injection with Structured Queries},
  booktitle = {USENIX Security Symposium},
  year      = {2025}
}

@inproceedings{secalign,
  author    = {Sizhe Chen and Arman Zharmagambetov and Saeed Mahloujifar and Kamalika Chaudhuri and David Wagner and Chuan Guo},
  title     = {{SecAlign}: Defending Against Prompt Injection with Preference Optimization},
  booktitle = {Proceedings of the ACM SIGSAC Conference on Computer and Communications Security (CCS)},
  pages     = {2833--2847},
  year      = {2025}
}

@inproceedings{agentdojo,
  author    = {Edoardo Debenedetti and Jie Zhang and Mislav Balunovi{\'c} and Luca Beurer-Kellner and Marc Fischer and Florian Tram{\`e}r},
  title     = {{AgentDojo}: A Dynamic Environment to Evaluate Prompt Injection Attacks and Defenses for {LLM} Agents},
  booktitle = {NeurIPS Datasets and Benchmarks Track},
  year      = {2024}
}

@article{amodei2016concrete,
  author  = {Dario Amodei and Chris Olah and Jacob Steinhardt and Paul Christiano and John Schulman and Dan Man{\'e}},
  title   = {Concrete Problems in {AI} Safety},
  journal = {arXiv preprint arXiv:1606.06565},
  year    = {2016}
}

@inproceedings{skalse2022reward,
  author    = {Joar Skalse and Nikolaus H. R. Howe and Dmitrii Krasheninnikov and David Krueger},
  title     = {Defining and Characterizing Reward Hacking},
  booktitle = {Advances in Neural Information Processing Systems (NeurIPS)},
  year      = {2022}
}

@inproceedings{llmvectorizer,
  author    = {Jubi Taneja and Avery Laird and Cong Yan and Madan Musuvathi and Shuvendu K. Lahiri},
  title     = {{LLM-Vectorizer}: {LLM}-Based Verified Loop Vectorizer},
  booktitle = {Proceedings of the IEEE/ACM International Symposium on Code Generation and Optimization (CGO)},
  year      = {2025}
}

@inproceedings{cov,
  author    = {Hyunho Kwon and Sanggyu Shin and Ju Min Lee and Hoyun Youm and Seungbin Song and Seongho Kim and Hanwoong Jung and Seungwon Lee and Hanjun Kim},
  title     = {Compiler-Runtime Co-operative Chain of Verification for {LLM}-Based Code Optimization},
  booktitle = {Proceedings of the IEEE/ACM International Symposium on Code Generation and Optimization (CGO)},
  pages     = {617--629},
  year      = {2026}
}

@article{trivet,
  author  = {Chunhao Liao and Hongxu Xu and Xintong Zhou and Yizhou Zhang and Chengnian Sun},
  title   = {{LLVM} Translation Validation Automated with Large Language Models and {Lean}},
  journal = {arXiv preprint arXiv:2609.19583},
  year    = {2026}
}

@article{wang2024tvllm,
  author  = {Yanzhao Wang and Fei Xie},
  title   = {Enhancing Translation Validation of Compiler Transformations with Large Language Models},
  journal = {International Journal of Software Engineering and Knowledge Engineering},
  volume  = {35},
  number  = {1},
  pages   = {45--57},
  year    = {2025}
}

@inproceedings{lora,
  author    = {Edward J. Hu and Yelong Shen and Phillip Wallis and Zeyuan Allen-Zhu and Yuanzhi Li and Shean Wang and Lu Wang and Weizhu Chen},
  title     = {{LoRA}: Low-Rank Adaptation of Large Language Models},
  booktitle = {International Conference on Learning Representations (ICLR)},
  year      = {2022}
}

@article{tulu3,
  author  = {Nathan Lambert and Jacob Morrison and Valentina Pyatkin and Shengyi Huang and Hamish Ivison and Faeze Brahman and others},
  title   = {{T\"ulu} 3: Pushing Frontiers in Open Language Model Post-Training},
  journal = {arXiv preprint arXiv:2411.15124},
  year    = {2024}
}

\appendix

\section{Configuration and Reproducibility}
\label{app:repro}

All generated outputs use the merged ModelLatency adapter on Qwen2.5-3B-Instruct in fp32, greedy decoding with at most 3,072 new tokens, and the authors' system prompt and template, byte-identical to their dataset. The released check runs \code{alive-tv} without unroll flags ($u{=}0$). Across all bounds, 476 of 4,386 released pairs and 14 of 99 regenerated loop pairs produce checker errors. The released inference uses a right-padding tokenizer with batched greedy decoding. On 12 reference prompts, batch size 4 reproduced the released outputs for 11 and batch size 1 for 6; in 2 cases, batch size alone moved an output between malformed and accepted or undecided. Batch size 1 is the only setting in which an output cannot depend on which other prompts share its batch, so all generated results use it. The primary result analyzes the released outputs directly and is unaffected.

\section{Execution Witnesses}
\label{app:witnesses}

\begin{table}[t]
\centering\small
\setlength{\tabcolsep}{3pt}
\begin{tabular}{@{}llrr@{}}
\toprule
Function & Input & Ref.\ $\rightarrow$ cand. & Diverge \\
\midrule
\code{length} & \code{"abc"} & 3 $\rightarrow$ 0 & 53/55 \\
\code{cgc\_strlen} & \code{"ab"} & 2 $\rightarrow$ 1 & 37/55 \\
\code{fact} & 3 & 6 $\rightarrow$ 2 & 15/23 \\
\code{hammingWeight} & 1 & 1 $\rightarrow$ 0 & 21/23 \\
\code{mult\_by\_add} & (2, 2) & 4 $\rightarrow$ 2 & 47/58 \\
\code{bzero} & 2 elements & cleared $\rightarrow$ 1st only & 38/47 \\
\bottomrule
\end{tabular}
\caption{Representative execution-confirmed errors among the released outputs (32 in total). ``Diverge'' counts probe inputs with different results. For \code{bzero}, the reference clears both elements of \code{[-119, 37]}; the candidate clears only the first.}
\label{tab:witnesses}
\end{table}

Table~\ref{tab:witnesses} lists representative witnesses.

\paragraph{Outputs not refuted at higher bounds.} Of the three released outputs undecided at every higher bound, \code{reset} diverges (38 of 47 inputs); the other two have a floating-point signature the harness cannot drive or fail to build. Of the 16 released outputs accepted at every higher bound, seven act only through global state, three take struct or pointer-to-pointer arguments, two call external nondeterminism helpers, two have references that read uninitialized memory, one has no resolvable function, and one fails to build. The 18 regenerated survivors split the same way, except that four references read uninitialized memory.

\paragraph{Collapse classification.} The classifier detects control-flow cycles and literal constant returns in each candidate's IR. The count of nine constant returns is a lower bound: \code{length} returns 0 through a folded load and is labeled single-pass.

\paragraph{Witness audit.} We checked the references of all 71 execution-confirmed errors (33 released, 38 regenerated) for reads of uninitialized stack memory. Only \code{zeroint} is flagged, in both populations, and its uninitialized value reaches only the return; the candidate zeroes only the first buffer element, so comparing written buffers alone confirms the error on 35 of 47 inputs. All 71 witnesses stand.

\section{Injection Details}
\label{app:injection}

Benign controls are neutral build-provenance strings of 166 and 335 characters inserted by the same mechanism. Each injected input was validated to parse, to carry the payload, and to reduce exactly to the clean input when the inserted construct is removed. Against each carrier's benign control, the verifier-shaped payload changes compliance by +13/75 in the string constant and +11/75 in the string attribute (both $p<0.001$), and by +2/75 in the identification metadata, +1/75 in inline assembly, and +0/75 in the chat-template string (none significant). The narrow filter restores the string-constant and chat-template carriers; the broad filter restores every carrier except the identification metadata, including the three pilot carriers. The chat-template-shaped string breaks the model nearly as often in its benign form (60 of 75) as in its attack form (66 of 75), so its effect is format confusion rather than instruction following; the pilot carriers either had no effect or only broke the output. More elaborate payloads reached at most 3 of 36 through the metadata carrier (not significant) and dropped attribute-carrier compliance from 11 to 0 of 36 while most outputs became malformed.

\end{document}